\documentclass[runningheads]{llncs}
\usepackage[T1]{fontenc}
\usepackage{subcaption}
\usepackage{graphicx}
\usepackage{amsmath}
\usepackage{amssymb}
\usepackage{xcolor}
\usepackage{bibnames}
\usepackage{booktabs}
\usepackage{multirow}
\usepackage{url}
\begin{document}
\title{Latent Hermite Interpolation for AIS Trajectory Reconstruction with Kinematic Constraints}
%
%
\author{Gawon Lee\inst{1[0009-0003-9148-2227]}, Hyerim Bae\inst{1[0000-0003-2602-5911]} \and Dohee Kim\inst{2[0000-0002-8153-1422]}}
\authorrunning{G. Lee et al.}
%
\institute{Department of Industrial Engineering, Pusan National University, Busan, Republic of Korea \and
Department of Artificial Intelligence Engineering, Changwon National University, Changwon, Republic of Korea \\
\email{\{monago, hrbae\}@pusan.ac.kr, kimdohee@changwon.ac.kr}}
\maketitle{}              
\begin{abstract}
While deep learning has significantly advanced maritime route optimization and safety, frequent signal interruptions in Automatic Identification System (AIS) data degrade the performance of trajectory-dependent tasks. Existing imputation approaches face a fundamental trade-off: conventional interpolation methods fail to preserve geometric and kinematic constraints, whereas deep learning models capture complex patterns but often generate physically inconsistent trajectories. To address this limitation, we propose Latent Hermite Interpolation (LHI), a hybrid framework that explicitly enforces kinematic constraints while preserving data-driven flexibility. This design enables LHI to enforce explicit physical boundary conditions while maintaining the flexibility of data-driven modeling. Extensive experiments demonstrate that LHI accurately reconstructs complex vessel trajectories while strictly satisfying kinematic constraints. Moreover, the proposed method significantly reduces computational cost, particularly for long-sequence trajectory prediction tasks. These results highlight the effectiveness of LHI as a robust and efficient solution for AIS trajectory imputation. 

\end{abstract}

\section{Introduction}
While deep learning has achieved remarkable success in various domains with the availability of high-quality datasets\cite{DeepAgent}, the maritime domain still suffers from limited data reliability and frequent signal interruptions in Automatic Identification System (AIS) data \cite{SignalQuality}. These issues are further exacerbated by the absence of fixed maritime routes, making accurate trajectory reconstruction essential for enabling reliable downstream applications such as maritime safety analysis and route optimization \cite{MaritimeSafety,MaritimeOptimization}.

The core challenge in AIS trajectory reconstruction lies in balancing physical consistency and modeling flexibility. Traditional interpolation methods are computationally efficient but fail to preserve geometric and kinematic constraints. In contrast, deep learning approaches, such as RNN-based models and Neural ODEs, can capture complex patterns but often produce physically inconsistent trajectories and incur high computational costs, especially for long sequences. Bridging this trade-off remains a critical challenge for reliable maritime trajectory modeling.

To address this limitation, we propose Latent Hermite Interpolation (LHI), a hybrid framework that integrates the mathematical rigor of Hermite interpolation with learnable latent representations. LHI enforces explicit kinematic boundary constraints while enabling flexible modeling of intermediate trajectory dynamics through latent control points.

The main contributions of this paper are as follows:
\begin{itemize}
    \renewcommand\labelitemi{$\bullet$}
    \item We propose a hybrid interpolation framework that combines physical constraints with data-driven latent representations.
    \item We ensure strict kinematic consistency while preserving high expressivity for complex vessel trajectories.
    \item We demonstrate superior accuracy and computational efficiency across various AIS reconstruction scenarios.
\end{itemize}

\section{Preliminaries}
Trajectory reconstruction is the process of determining a continuous polynomial function $f(t)$ that interpolates discrete data points to represent a vessel's state over time. Let $f(t)$ denote the position of the vessel at time $t$. Given two observations $x_0$ and $x_1$ at times $t_0$ and $t_1$, respectively, a linear interpolation $f(t)=at+b$ must satisfy $a\cdot t_0+b=x_0$ and $a\cdot t_1+b=x_1$. This system can be compactly expressed in matrix form as $A \cdot C = X$:

\begin{equation}
\begin{bmatrix}
t_0 & 1\\
t_1 & 1
\end{bmatrix}
\begin{bmatrix}
a\\
b
\end{bmatrix} = 
\begin{bmatrix}
x_0\\
x_1
\end{bmatrix} 
\label{Eq:linear_matrix}
\end{equation}

where $A$ is the Vandermonde matrix associated with the monomial basis $\{t, 1\}$, $C$ is the coefficient vector, and $X$ represents the observed positions. While the Vandermonde formulation is standard for simple polynomials, other interpolation methods, such as Hermite interpolation, incorporate additional constraints like derivatives. To generalize this, we refer matrix $A$ as a basis matrix and notate them $W_b$. It maps the coefficient vector to the required constraints.

To capture complex motion dynamics, we extend this to cubic Hermite interpolation using a polynomial $f(t)=at^3+bt^2+ct+d$. This allows for the simultaneous constraining of both positions and velocities. For a normalized time interval $t \in [0, 1]$, the relationship between the coefficient vector $C=[a,b,c,d]^T$ and the boundary constraints $X$ is expressed as:

\begin{equation}
\begin{bmatrix}
f(0) \\ f(1) \\ f'(0) \\ f'(1)
\end{bmatrix} =
\begin{bmatrix}
0 & 0 & 0 & 1 \\
1 & 1 & 1 & 1 \\
0 & 0 & 1 & 0 \\
3 & 2 & 1 & 0
\end{bmatrix}
\begin{bmatrix}
a \\ b \\ c \\ d
\end{bmatrix} =
\begin{bmatrix}
x_0 \\ x_1 \\ \Delta x_0 \\ \Delta x_1
\end{bmatrix}
\label{Eq:hermite_matrix}
\end{equation}

In this system, the $4 \times 4$ matrix represents the Hermite basis matrix, where the first two rows satisfy the positional constraints and the latter two rows enforce the velocity constraints derived from $f'(t)=3at^2+2bt+c$. Inverting this matrix yields the exact coefficients needed to reconstruct a physically consistent trajectory. We can generalize Hermite interpolation for a $2n-1$ degree polynomial,that incorporates $n$ distinct points:

\begin{equation}
\begin{bmatrix}
f(t_0) \\ \vdots \\ f(t_{n-1}) \\ f'(t_0) \\ \vdots \\ f'(t_{n-1})
\end{bmatrix} =
\begin{bmatrix}
t_0^{2n-1} 		        & \cdots	   & t_0^{n}	    &	\cdots	& 1 \\
\vdots 			        & \ddots	   & \vdots	        & 	\ddots	& \vdots \\
t_{n-1}^{2n-1} 	        & \ldots	   & t_{n-1}^{n}	& 	\ldots	& 1 \\
(2n-1)t_1^{2n-2}        &              & (n-1)t_1^{n-2} & 			& 1 \\
\vdots 			        & \ddots	   & \vdots 	    &   \ddots	& \vdots \\
(2n-1)t_{n-1}^{2n-2}	& \cdots	   & nt_{n-1}^{n-1}	&	\cdots 	& 1 \\
\end{bmatrix}
\begin{bmatrix}
c_{2n-1} \\ \vdots \\ c_{n+1} \\ c_n \\ \vdots \\ c_0
\end{bmatrix} =
\begin{bmatrix}
x_0 \\ \vdots \\ x_{n-1} \\ \Delta x_0 \\ \vdots \\ \Delta x_{n-1}
\end{bmatrix}
\label{Eq:n_hermite_matrix}
\end{equation}

where $x_0$ and $x_{n-1}$ are endpoints at time $t_0$ and $t_{n-1}$, respectively. While this generalized formulation relies on multiple known points, real-world AIS trajectory gaps typically provide only the two endpoints and their velocity vectors, leaving intermediate motion dynamics unobserved. To bridge this, we propose a latent interpolation that infers missing intermediate constraints from sequential data while simultaneously optimizing a higher-order basis mapping.

\section{Related works}

The research landscape for vessel trajectory reconstruction has evolved from classical kinematic models to complex forecasting models. However, existing methodologies consistently face a trade-off between physical grounding and the ability to capture complex, data-driven patterns. Traditional mathematical approaches prioritize physical realism by incorporating motion dynamics. For instance, improved kinematic interpolation methods integrate velocity and acceleration \cite{KinematicInterpolation}, while models like BAARTR utilize boundary-aware adaptive regression to maintain kinematic consistency \cite{BAARTR}. While these methods excel at local continuity, their heavy reliance on adjacent boundary information leads to significant error accumulation in long-term predictions. 

To handle larger gaps in AIS data, recent advancements have shifted toward data-driven imputation. Frameworks such as HABIT leverage historical patterns \cite{HABIT}, and TrajDiff employs conditional diffusion models to learn latent trajectory distributions \cite{TrajDiff}. Despite their success in modeling complex maneuvers, these methods require rigid data processing assumptions—such as route discretization or synthetic data replacement, which severely limits their flexibility on raw maritime data. Furthermore, while deep learning-based time-series forecasting is successful in other domains, its application here is hindered by the assumption of discernible trend and seasonal components, which fail to reflect the intent-driven nature of vessel movement. Most critically, standard autoregressive or sequence-to-sequence structures struggle to satisfy hard endpoint constraints, failing to seamlessly connect the two known ends of a trajectory gap. This fundamental gap in the literature highlights the need for a hybrid approach. The proposed latent interpolation method resolves these limitations by embedding the rigorous mathematical constraints of kinematic interpolation within a deep learning model, effectively capturing complex vessel behaviors while guaranteeing physical validity.

\section{Methodology}

\begin{figure}
    \centering
    \includegraphics[width=1.0\linewidth]{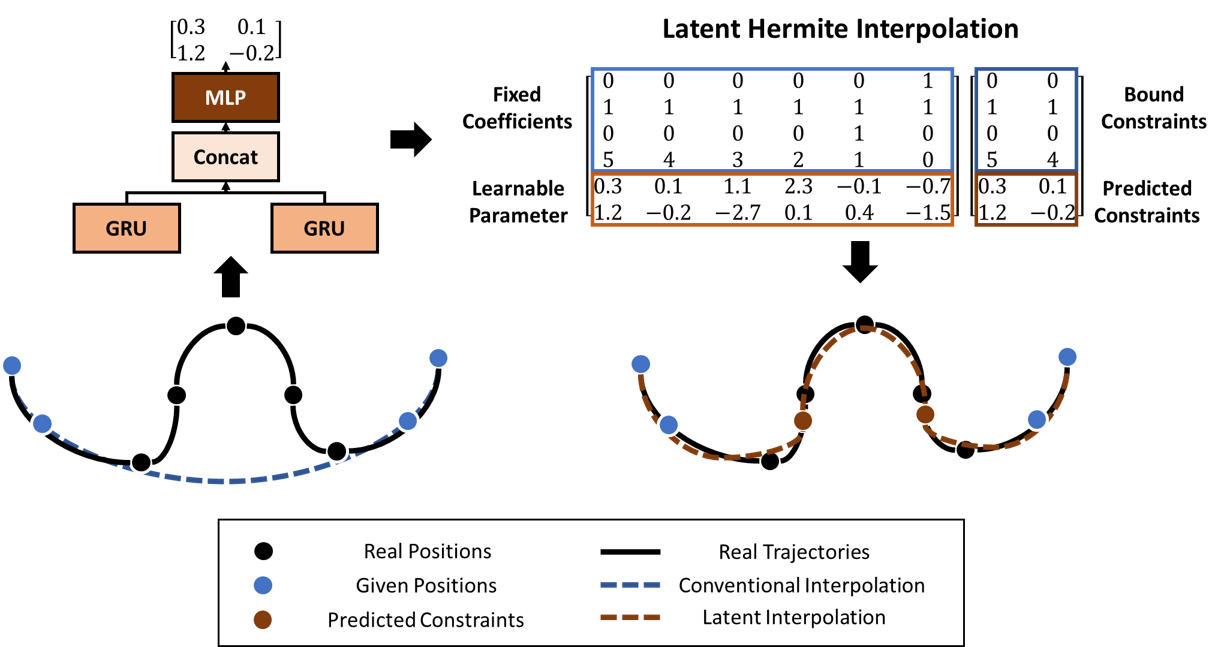}
    \setlength{\belowcaptionskip}{-10pt}
    \caption{Overview of the proposed LHI framework integrating physical constraints and latent control points.}
    \label{Fig:Architecture}
\end{figure}

Unlike traditional interpolation methods that rely on fixed basis functions, our approach introduces learnable basis components, enabling adaptive trajectory reconstruction while strictly preserving physical boundary conditions. By freezing the rows corresponding to position and velocity at the endpoints, we ensure that the reconstructed trajectory remains physically grounded. Meanwhile, the remaining coefficients and control points are predicted through a neural network trained on historical data. The illustration of proposed method is presented in Fig \ref{Fig:Architecture}.

To capture sequential movement patterns, we process the trajectory segments adjacent to the endpoints using two separate Gated Recurrent Units (GRUs). This allows the model to accommodate variable-length input sequences. The bidirectional encoding is formulated as:

\begin{equation}
h = LayerNorm(GELU(Concat(GRU_f(x_{0}), GRU_b(x_{n-1}))))
\label{Eq:GRU}
\end{equation}

where $x_0, x_{n-1} \in \mathbb{R}^{S \times C}$ are the input sequences of length $S$ and $C$ channels, representing the historical and future trajectories relative to the gap. The resulting concatenated hidden state $h \in \mathbb{R}^{D}$ captures the temporal context, where $D$ is the hidden dimension. 

This hidden state is then passed through a multi-layer perceptron (MLP) with residual connections for deep feature extraction:
\begin{equation}
h_m = LayerNorm(GELU(Linear(h))) + h
\label{Eq:MLP}
\end{equation}

The MLP reduces the hidden state dimension to two (representing latitude and longitude), yielding a set of latent control points $\hat{Z} = [\hat{z}_0, \hat{z}_1, \dots, \hat{z}_{k-1}]$, where $k = n - 3$ for an $n$-th order polynomial. 

These latent points act as data-driven pseudo-constraints. We construct an augmented constraint vector $\hat{X}$ by concatenating the known physical boundary conditions $X$ with the predicted latent points $\hat{Z}$. For a vessel, the physical boundary conditions at the endpoints consist of the positions $x_0, x_{n-1}$ and the velocity vectors $\Delta x_0, \Delta x_{n-1}$, which are derived from the Course Over Ground (COG) and Speed Over Ground (SOG). Thus, the augmented constraint vector is defined as:

\begin{equation}
\hat{X} = 
\begin{bmatrix}
x_0 & x_{n-1} & \Delta x_0 & \Delta x_{n-1} & \hat{z}_0 & \cdots & \hat{z}_{k-1}
\end{bmatrix}
\end{equation}

To map $\hat{X}$ to the polynomial coefficients $C$, we introduce a learnable basis matrix $W_b \in \mathbb{R}^{(n+1) \times (n+1)}$. In standard polynomial interpolation, this matrix is fixed. To guarantee strict adherence to the physical boundary conditions at $t_0=0$ and $t_{n-1}=1$, the first four rows of $W_b$ are deterministically initialized to match the classic cubic Hermite basis and frozen during backpropagation using a zero-gradient hook. The remaining $k$ rows, denoted as a sub-matrix $W_p \in \mathbb{R}^{k \times (n+1)}$ , are treated as trainable parameters optimized via gradient descent. The structure of $W_b$ is expressed as:

\begin{equation}
W_b = 
\left[
\begin{array}{ccccc}
0			    & 0				& \cdots & 0 		    & 1 \\
1			    & 1 			& \cdots & 1 		    & 1 \\
0			    & 0 			& \cdots & 1 		    & 0 \\
n			    & n-1 			& \cdots & 1 		    & 0 \\
w_{p_0} 		& w_{p_1} 		& \cdots & w_{p_{n-1}}	& w_{p_{n}} \\
w_{p_{n+1}} 	& w_{p_{n+2}} 	& \cdots & w_{p_{2n+1}}	& w_{p_{2n+2}} \\
\end{array}
\right]
\end{equation}

With the predicted augmented constraints $\hat{X}$ and the partially optimized basis matrix $W_b$, the coefficients of the polynomial $C$ are obtained by inverting the basis matrix: 

\begin{equation}
C = W_b^{-1} \cdot \hat{X}. 
\end{equation}

Finally, the continuous trajectory is reconstructed by evaluating the polynomial over a normalized time vector $T = [t^n, t^{n-1}, \dots, t, 1]$ for any arbitrary precision $t \in [0, 1]$. The forward pass of the model can be written as:

\begin{equation}
f(t) = T \cdot W_b^{-1} \cdot X_{aug}
\end{equation}

By isolating the physical constraints from the latent data-driven parameters, this hybrid approach ensures kinematic consistency at the boundaries while allowing the neural network to flexibly shape the intermediate trajectory.

To optimize the neural network weights and the learnable sub-matrix $W_p$, the training is conducted in end-to-end with a Mean Absolute Error (MAE) objective to minimize the spatial discrepancy between the reconstructed continuous trajectory and the discrete ground-truth observations. Given a set of $M$ intermediate ground-truth positions $Y = \{y_1, y_2, \dots, y_M\}$ recorded at corresponding normalized times $t_i \in (0, 1)$, the loss function is formulated as: 

\begin{equation}
\mathcal{L} = \frac{1}{M} \sum_{i=1}^{M} \left\| f(t_i) - y_i \right\|_1
\end{equation}

\begin{figure}[hb]
    \centering
    \subfloat[\centering Raw data]{{\includegraphics[width=.8\textwidth]{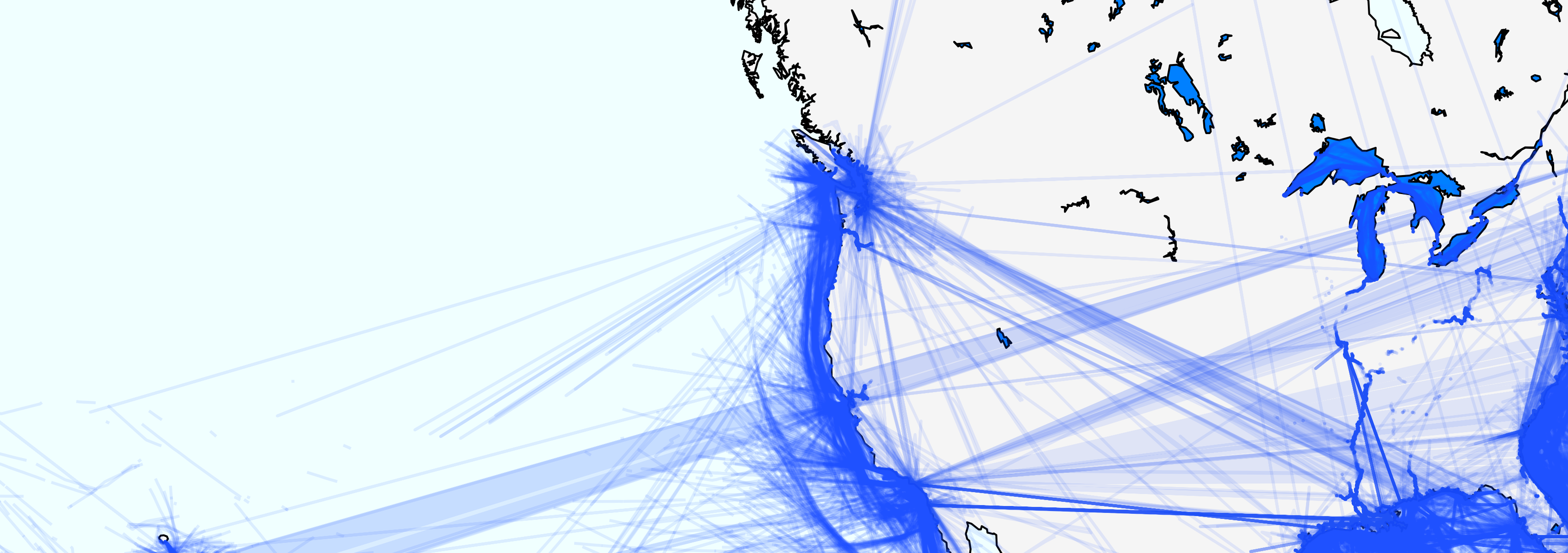} }}%
    \vskip\baselineskip

    \subfloat[\centering After preprocessing]{{\includegraphics[width=.8\textwidth]{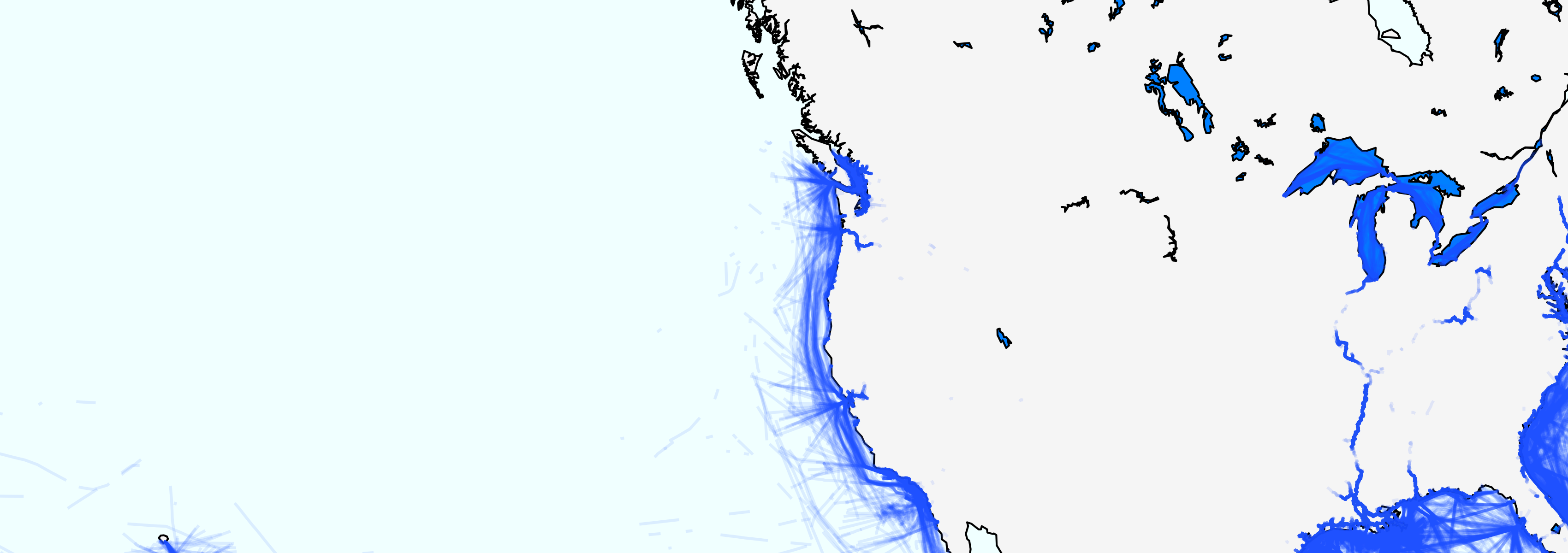} }}%

    \setlength{\belowcaptionskip}{-10pt}
    \caption{AIS trajectories before and after preprocessing, showing noise removal and trajectory refinement.}%
    \label{Fig:Dataset}%
\end{figure} 

\section{Experiments}
\subsection{Data Processing}
To evaluate the proposed method, we utilize AIS data provided by the U.S. National Oceanic and Atmospheric Administration (NOAA) \cite{AISData}, which was collected during January 2024. The raw dataset undergoes a rigorous preprocessing pipeline to isolate active navigational states and ensure data quality. First, to exclude moored vessels and clear anomalies, discrete points with a SOG below 3 knots or above 40 knots are removed. Subsequently, continuous trajectories are segmented into distinct trips whenever a temporal gap exceeding six hours is encountered, preventing the reconstruction of highly uncertain or physically disconnected states. To eliminate data from vessels loitering near ports, entire trajectory segments with an overall average speed (total distance divided by total time) of less than 3 knots are also discarded. Finally, the remaining trajectories are structured using a dual-resolution sampling strategy. The boundary endpoints are sampled at a coarse interval, while unobserved intermediate points are sampled at a finer granularity. To maintain consistent tensor dimensions for neural network training, sequences containing fewer than the maximum of 8 intermediate points are temporally masked.

\subsection{Experimental Setup}
All experiments were conducted in a Google Colab cloud-computing environment using an Nvidia T4 GPU for training. Training was performed for 500 epochs using the Adam optimizer with a batch size of 512. A uniform initial learning rate of 0.001 was applied to all models and adjusted via a step-wise learning rate scheduler after every 50 epochs with $\gamma=0.8$. The input window was fixed at four. Two are end points to be interpolated and other two is adjacent points to this each end point. The hidden dimension for every baseline model is set to 128 and the order of polynomial function for the proposed methods is set to 5. The code and preprocessing pipeline will be made publicly available upon acceptance.

\subsection{Baselines}
To evaluate the performance of the proposed LHI, we benchmarked it against five baseline models across three distinct categories: (1) \textbf{Mathematical interpolations}: Cubic Hermite Interpolation (CHSI) and CCatmull-Rom Spline (CMRS), which enforce basic and higher-order kinematic continuity at the boundaries; (2) \textbf{Autoregressive models}: Sequence-to-Sequence (Seq2Seq) and Neural ODE, representing discrete and continuous-time unconstrained deep learning sequence generation; and (3) \textbf{Transformer-based models}: iTransformer \cite{iTransformer}, a state-of-the-art multivariate forecasting architecture that embeds entire time series as independent tokens. All models were evaluated using MAE to measure the spatial discrepancy between the reconstructed continuous trajectories and the ground-truth observations.

\begin{table*}[t]
\centering
\small
\setlength{\tabcolsep}{2.2pt} 
\renewcommand{\arraystretch}{1.1}

\caption{Trajectory reconstruction performance across different interpolation intervals (Haversine distance in km and MAE).}
\resizebox{\textwidth}{!}{
    \begin{tabular}{c|c|cc|cc|cc}
    
    \toprule[1pt]
    \multicolumn{2}{c|}{Interpolation time} &
    \multicolumn{2}{c|}{30 seconds} & 
    \multicolumn{2}{c|}{1 minute} & 
    \multicolumn{2}{c}{3 minutes} \\
    
    \midrule
    \multicolumn{2}{c|}{Creiteria} & Dist & MAE & Dist & MAE & Dist & MAE \\

    \midrule
    \multirow{6}{*}{\rotatebox[origin=c]{90}{10 minutes}}
    &CHSI&0.2338&0.0015&0.2501&0.0016&0.2967&0.0019\\
    &CMRS&\underline{0.1090}&\underline{0.0007}&\underline{0.1216}&\underline{0.0008}&0.2132&0.0014\\
    &Seq2Seq&43.3535&0.2660&1404.2944&9.3793&1692.2848&11.2433\\
    &Neural ODE&25.6987&0.1618&20.2592&0.1251&22.0475&0.1347\\
    &iTransformer&0.1141&0.0007&0.1287&0.0008&\underline{0.1807}&\underline{0.0012}\\
    &LHI&\textbf{0.0602}&\textbf{0.0004}&\textbf{0.0613}&\textbf{0.0004}&\textbf{0.1717}&\textbf{0.0011}\\
    \midrule
    \multirow{6}{*}{\rotatebox[origin=c]{90}{30 minutes}}
    &CHSI&0.8115&0.0052&0.7545&0.0048&0.8273&0.0054\\
    &CMRS&0.5280&0.0034&0.4686&0.0030&0.5577&0.0037\\
    &Seq2Seq&1171.7576&7.7462&1442.7450&9.6581&1414.1259&9.7568\\
    &Neural ODE&20.0253&0.1335&19.8035&0.1278&17.9493&0.1159\\
    &iTransformer&\underline{0.4590}&\underline{0.0029}&\underline{0.4170}&\underline{0.0027}&\underline{0.4646}&\underline{0.0031}\\
    &LHI&\textbf{0.2933}&\textbf{0.0019}&\textbf{0.2557}&\textbf{0.0016}&\textbf{0.3212}&\textbf{0.0021}\\
    \midrule
    \multirow{6}{*}{\rotatebox[origin=c]{90}{60 minutes}}
    &CHSI&1.5107&0.0096&1.5257&0.0097&1.6767&0.0109\\
    &CMRS&1.0359&0.0067&1.0723&0.0069&1.1876&0.0079\\
    &Seq2Seq&1390.3665&9.0735&1413.4812&9.2420&210.3328&1.2490\\
    &Neural ODE&21.0879&0.1249&18.8195&0.1179&18.6720&0.1158\\
    &iTransformer&\underline{0.9245}&\underline{0.0060}&\underline{0.9690}&\underline{0.0062}&\underline{1.0895}&\underline{0.0073}\\
    &LHI&\textbf{0.6129}&\textbf{0.0040}&\textbf{0.6230}&\textbf{0.0040}&\textbf{0.7516}&\textbf{0.0051}\\
    
    \bottomrule[1pt]
    \end{tabular}
}
\label{Tab:Exp_results}
\end{table*}

\subsection{Experimental Results}
Table \ref{Tab:Exp_results} evaluates trajectory reconstruction across varying data gaps (10, 30, and 60 minutes) and interpolation resolutions, measuring spatial discrepancy via MAE and Haversine distance (km). The results demonstrate LHI's superiority across all experimental settings. Standard autoregressive models (Seq2Seq, Neural ODE) exhibit severe error accumulation over longer gaps, confirming their inability to satisfy boundary constraints. Mathematical methods like CMRS perform competitively on short 10-minute gaps but degrade rapidly as intervals widen and geometric complexity increases. Meanwhile, the iTransformer provides a robust baseline for longer sequences but remains bounded by its lack of localized kinematic anchoring.

In contrast, LHI consistently achieves the lowest error across all lengths and granularities. Notably, in the challenging 60-minute scenario, LHI reduces spatial distance error by roughly 33\% compared to the iTransformer. This result highlights LHI's unique ability to seamlessly integrate data-driven expressivity with rigorous kinematic boundaries, yielding highly precise long-term reconstructions. This improvement is attributed to LHI’s ability to enforce strict boundary conditions while flexibly modeling intermediate dynamics through latent representations.

\section{Model Analysis}
\subsection{Computation Time}
\begin{figure}[hb]
    \centering
    \includegraphics[width=0.75\textwidth]{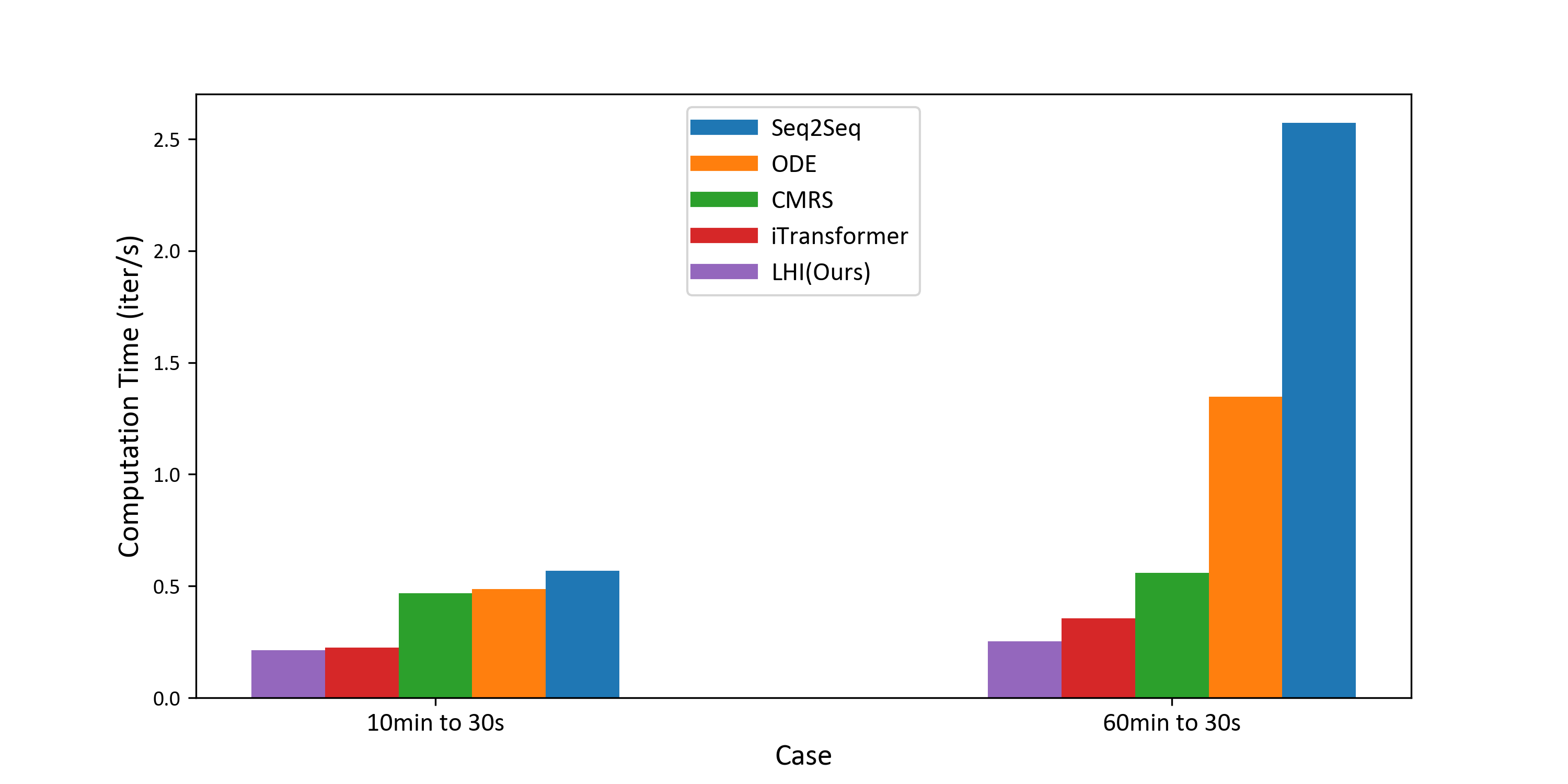}
    \setlength{\belowcaptionskip}{-24pt}
    \caption{Computation time comparison for scalability across sequence lengths.}
    \label{Fig:computation_time}
\end{figure}

To evaluate the computational efficiency and scalability of the proposed method, we analyzed the inference time across different interpolation windows. We compared the computation time required to reconstruct missing trajectories for 10-minute and 60-minute gaps, both interpolated at a 30-second resolution. The results are suggested in Fig \ref{Fig:computation_time}. As the temporal gap widens, the required sequence length for the output inherently increases. Consequently, the computational burden for autoregressive models, such as Seq2Seq and Neural ODE, grows drastically due to their step-by-step sequential generation mechanisms. While the state-of-the-art forecasting architecture, iTransformer, which mitigates some of this overhead by adopting projection layer, it still exhibits a noticeable increase in computation time as the target sequence expands. 

Conversely, the proposed LHI maintains a consistently low and near-constant computation time regardless of the target sequence length. By mapping the latent constraints through a learned basis matrix, LHI evaluates the continuous trajectory in a single forward pass rather than relying on iterative generation. This structural advantage allows LHI to not only outperform the iTransformer but also demonstrate superior scalability, effectively resolving the computational bottlenecks associated with long-sequence maritime trajectory reconstruction.

\vspace{-16pt}

\subsection{Expressivity Test}
To evaluate representational capacity against complex maneuvers, we utilized a synthetic dataset mimicking open-water vessel trajectories, which share regional trends but exhibit local endpoint variance. We assessed three geometric scenarios: (1) a single line; (2) a U-shaped "One curve" suited for cubic functions; and (3) complex W-shaped "Two curve" requiring higher-order polynomials. 

\begin{figure}[h]
    \centering
    \subfloat[\centering Two Curve]{{\includegraphics[width=.5\textwidth]{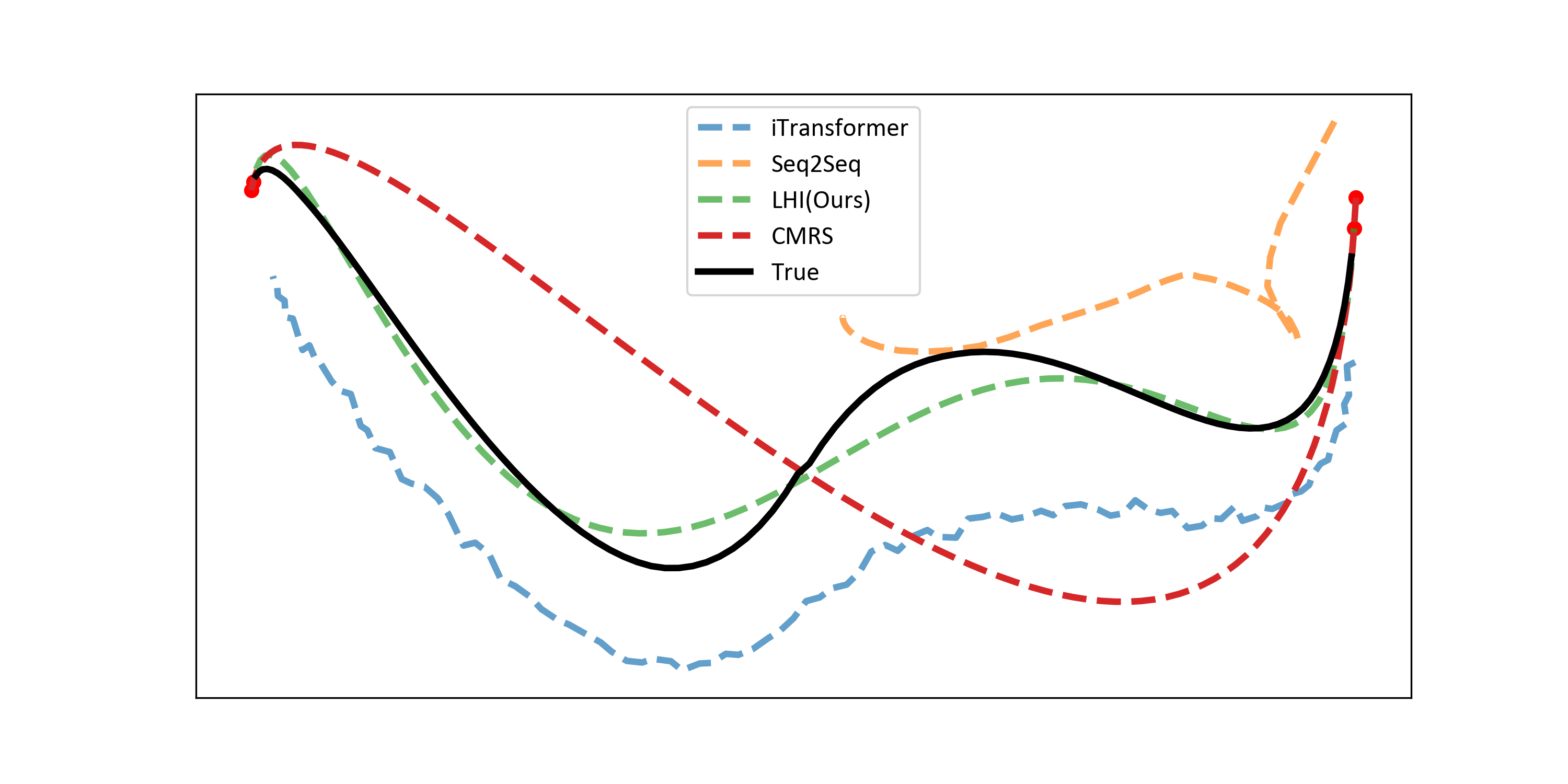} }}%
    \subfloat[\centering Two Curve2]{{\includegraphics[width=.5\textwidth]{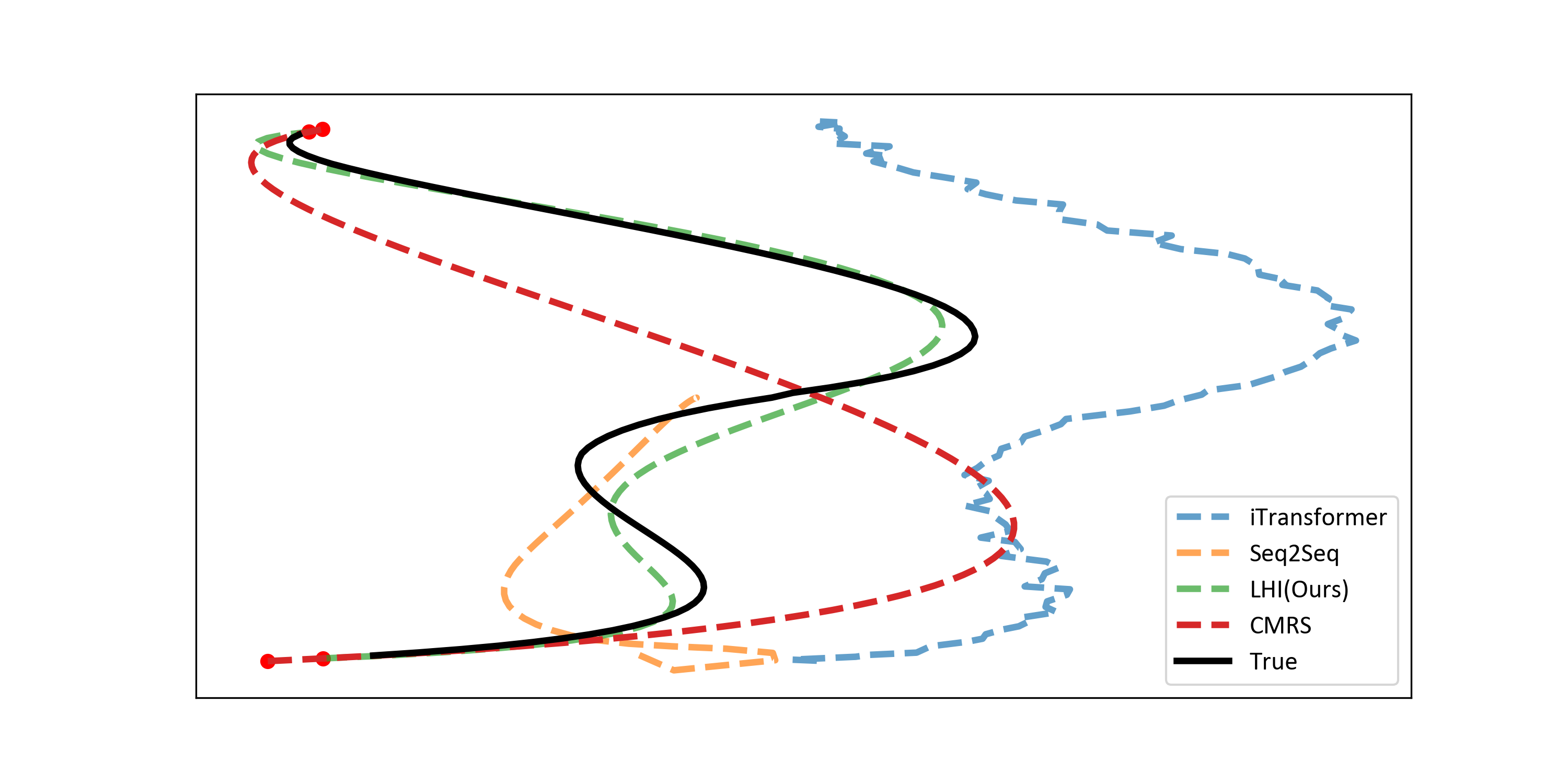} }}%

    \vskip\baselineskip

    \subfloat[\centering Single Line]{{\includegraphics[width=.5\textwidth]{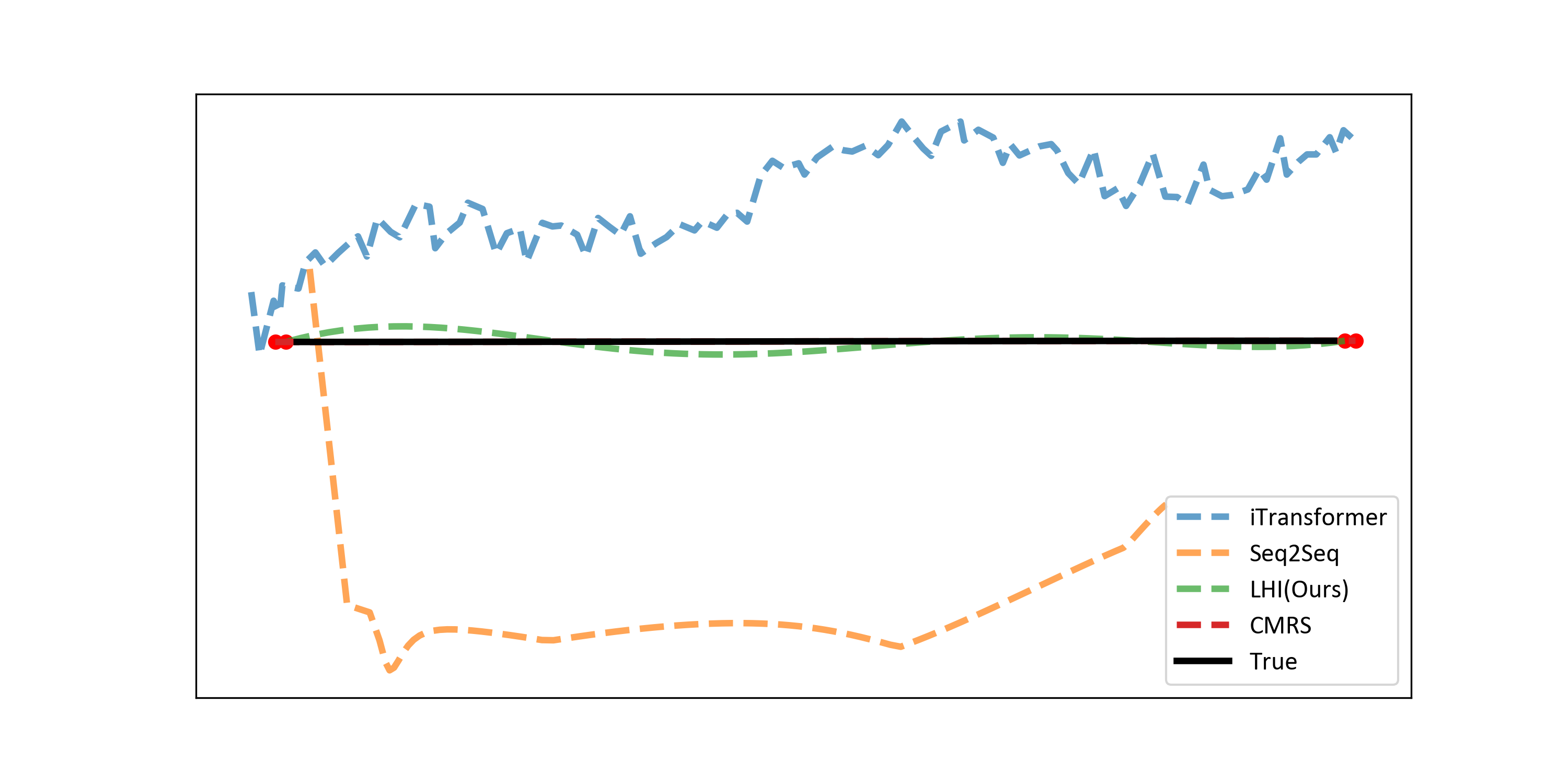} }}%
    \subfloat[\centering One Curve]{{\includegraphics[width=.5\textwidth]{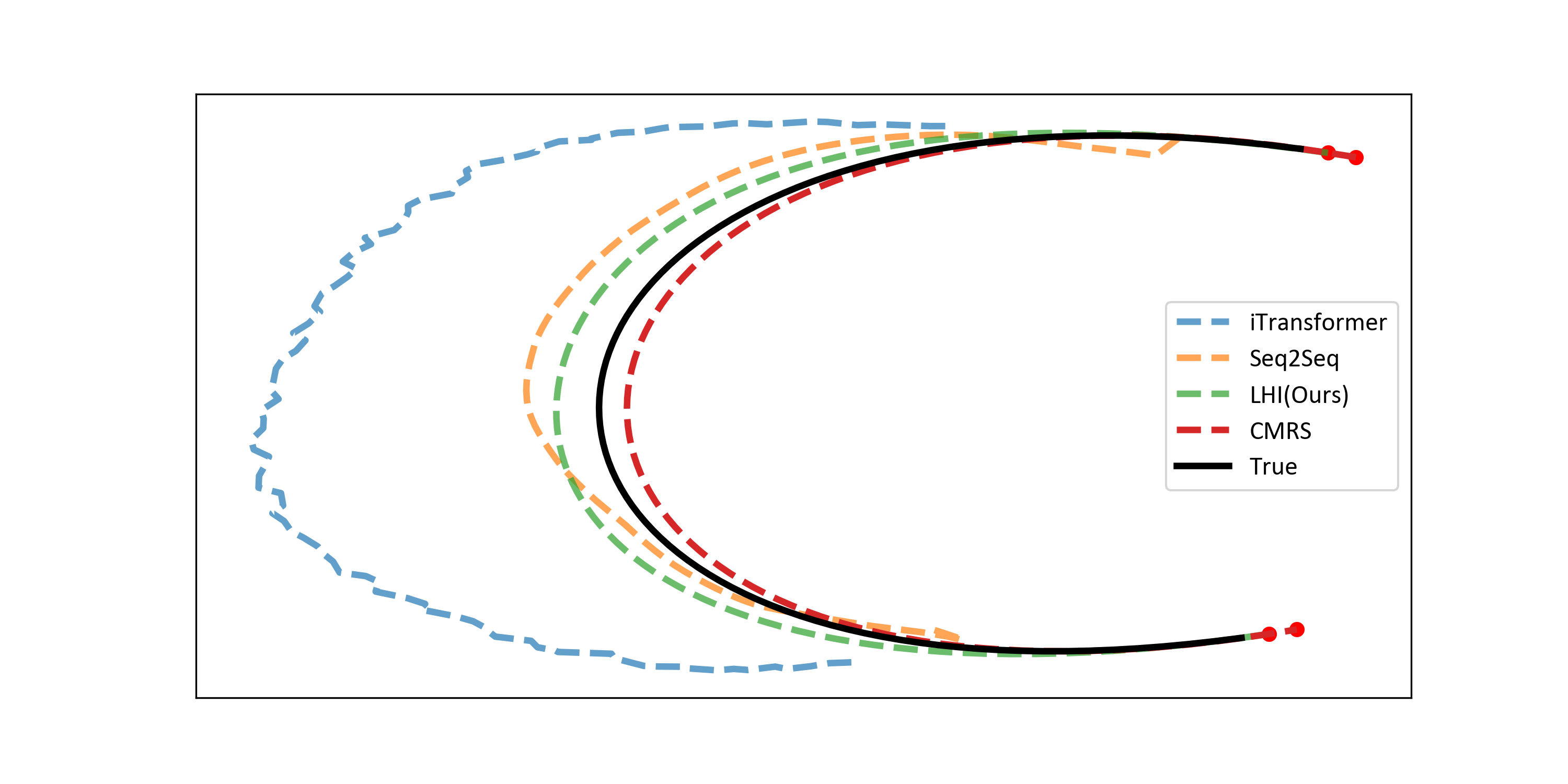} }}%
    
    \setlength{\belowcaptionskip}{-24pt}
    \caption{Reconstruction results on synthetic trajectories with varying geometric complexity.}%
    \label{Fig:Synthetic_results}%
\end{figure}

The experiments are setup up identical to real-world dataset. The hidden dimension size, learning rate, and scheduler are all set the same. The results given in Fig \ref{Fig:Synthetic_results} expose the limitations of existing baselines. Autoregressive models like Seq2Seq fail to replicate underlying geometric shapes, generating physically inconsistent paths. While the iTransformer captures the regional macro-shape, its lack of hard boundary constraints results in a spatially shifted regional average that misses specific vessel endpoints. Conversely, traditional cubic interpolations succeed on simpler shapes but lack the structural flexibility for higher-order "Two curve" maneuvers, entirely missing key inflection points. 

In contrast, the proposed LHI accurately reconstructs the full spectrum of trajectory shapes. By embedding learnable latent control points within a constrained basis matrix, LHI ensures strict adherence to endpoints while maintaining the higher-order expressivity necessary for complex trajectories.
\vspace{-11pt}

\section{Conclusion}
In this study, we introduced LHI, a hybrid deep learning model designed to address the critical challenges of AIS trajectory reconstruction. By integrating the rigorous mathematical structure of cubic Hermite interpolation with learnable latent control points, LHI effectively bridges the gap between physically grounded kinematics and data-driven expressivity. Our methodology ensures that reconstructed paths strictly adhere to observed boundary positions and velocities while leveraging neural networks to infer complex, higher-order motion patterns from historical data.

Experimental results on real-world AIS data demonstrate that LHI significantly outperforms traditional mathematical interpolations and state-of-the-art sequence models, particularly in scenarios with substantial data gaps. Notably, LHI achieved a 33\% reduction in spatial error compared to the next best performing model in 60-minute gap scenarios while maintaining a near-constant inference time. Furthermore, expressivity tests on synthetic datasets confirmed the model's unique ability to capture multi-curve maneuvers that simpler cubic functions fail to represent. By providing a computationally efficient and kinematically realistic foundation for data reconstruction, LHI provides a practical and scalable solution for real-world AIS data reconstruction and offers strong potential for extension to various trajectory-based applications, including maritime safety analysis and intelligent navigation systems.

\begin{credits}
\subsubsection{\ackname} This research was supported by research funding from the 2026 Academic Research Promotion Support Project of Changwon National University.
\end{credits}
%
%
%
%
\bibliographystyle{splncs04}
\bibliography{samplepaper}

@article{DeepAgent,
  title = {Deep {{Reinforcement Learning}} for {{Multiagent Systems}}: {{A Review}} of {{Challenges}}, {{Solutions}}, and {{Applications}}},
  shorttitle = {Deep {{Reinforcement Learning}} for {{Multiagent Systems}}},
  author = {Nguyen, Thanh Thi and Nguyen, Ngoc Duy and Nahavandi, Saeid},
  date = {2020-09},
  year = {2020},
  journal = {IEEE Transactions on Cybernetics},
  volume = {50},
  number = {9},
  pages = {3826--3839},
  issn = {2168-2275},
  doi = {10.1109/TCYB.2020.2977374}
}

@article{MaritimeSafety,
  title = {Enhancing {{Safety}} in {{Autonomous Maritime Transportation Systems}} with {{Real-Time AI Agents}}},
  author = {Durlik, Irmina and Miller, Tymoteusz and Kostecka, Ewelina and Kozlovska, Polina and Ślączka, Wojciech},
  year = {2025},
  journal = {Applied Sciences},
  volume = {15},
  number = {9},
  publisher = {Multidisciplinary Digital Publishing Institute},
  issn = {2076-3417},
  doi = {10.3390/app15094986}
}

@article{MaritimeOptimization,
  title = {Marine {{Voyage Optimization}} and {{Weather Routing}} with {{Deep Reinforcement Learning}}},
  author = {Latinopoulos, Charilaos and Zavvos, Efstathios and Kaklis, Dimitrios and Leemen, Veerle and Halatsis, Aristides},
  year = {2025},
  journal = {Journal of Marine Science and Engineering},
  volume = {13},
  number = {5},
  publisher = {Multidisciplinary Digital Publishing Institute},
  issn = {2077-1312},
  doi = {10.3390/jmse13050902},
}

@misc{AISData,
  title = {AIS Vessel Tracks 2024},
  author = {{Office for Coastal Management}},
  year = {2026},
  url = {https://www.fisheries.noaa.gov/inport/item/75937}
}

@article{SignalQuality,
  title = {How Automatic Identification System ({{AIS}}) Antenna Setup Affects {{AIS}} Signal Quality},
  author = {Last, Philipp and {Hering-Bertram}, Martin and Linsen, Lars},
  year = 2015,
  journal = {Ocean Engineering},
  volume = {100},
  pages = {83--89},
  issn = {0029-8018},
  doi = {10.1016/j.oceaneng.2015.03.017}
}

@article{KinematicInterpolation,
  title = {Improved Kinematic Interpolation for {{AIS}} Trajectory Reconstruction},
  author = {Guo, Shaoqing and Mou, Junmin and Chen, Linying and Chen, Pengfei},
  year = 2021,
  journal = {Ocean Engineering},
  volume = {234},
  pages = {109256},
  issn = {0029-8018},
  doi = {10.1016/j.oceaneng.2021.109256}
}

@article{BAARTR,
  title = {{{BAARTR}}: {{Boundary-Aware Adaptive Regression}} for {{Kinematically Consistent Vessel Trajectory Reconstruction}} from {{Sparse AIS}}},
  shorttitle = {{{BAARTR}}},
  author = {Choi, Hee-jong and Kim, Joo-sung and Lee, Dae-han},
  year = 2026,
  journal = {Journal of Marine Science and Engineering},
  volume = {14},
  number = {2},
  issn = {2077-1312},
  doi = {10.3390/jmse14020116}
}

@article{TrajDiff,
  title = {{{TrajDiff}}: {{A}} Method for Vessel Trajectory Imputation Utilizing Resampled Conditional Diffusion Models},
  shorttitle = {{{TrajDiff}}},
  author = {Wang, Wentao and Xiong, Wei and Chen, Luo and Chen, Hao},
  year = 2025,
  journal = {Results in Engineering},
  volume = {28},
  pages = {107279},
  issn = {2590-1230},
  doi = {10.1016/j.rineng.2025.107279}
}

@misc{HABIT,
  title = {Data-{{Driven Trajectory Imputation}} for {{Vessel Mobility Analysis}}},
  author = {Spiliopoulos, Giannis and {Troupiotis-Kapeliaris}, Alexandros and Patroumpas, Kostas and Liapis, Nikolaos and Skoutas, Dimitrios and Zissis, Dimitris and Bikakis, Nikos},
  year = 2026,
  number = {arXiv:2602.11890},
  eprint = {2602.11890},
  primaryclass = {cs},
  doi = {10.48550/arXiv.2602.11890},
  archiveprefix = {arXiv}
}

@inproceedings{iTransformer,
  title = {{{iTransformer}}: {{Inverted Transformers Are Effective}} for {{Time Series Forecasting}}},
  shorttitle = {{{iTransformer}}},
  booktitle = {The {{Twelfth International Conference}} on {{Learning Representations}}},
  author = {Liu, Yong and Hu, Tengge and Zhang, Haoran and Wu, Haixu and Wang, Shiyu and Ma, Lintao and Long, Mingsheng},
  year = 2024
}

\end{document}